\documentclass[twocolumn]{fairmeta}
\usepackage[utf8]{inputenc}
\usepackage{amsmath,amssymb,tabularx,colortbl,verbatim}
\newcommand{\abYes}{\textcolor{green!50!black}{\ensuremath{\checkmark}}}
\newcommand{\abNo}{\textcolor{red!75!black}{\ensuremath{\boldsymbol{\times}}}}
\AtBeginDocument{\let\cite\citep}
\title{Res-JEPA: Residual Prediction for Latent World Modeling}
\author[1,*]{Dongao Cai}
\author[2,*,\ddagger]{Bohan Hou}
\author[2]{Jiahua Dong}
\author[2]{Jiuning Gu}
\author[2]{Xianjing Han}
\author[3]{Na Zheng}
\author[2,\dagger]{Jianfei Yang}
\author[1,\dagger]{Xuemeng Song}

\affiliation[1]{Southern University of Science and Technology}
\affiliation[2]{Nanyang Technological University}
\affiliation[3]{Singapore Management University}

\contribution[*]{Equal contribution}
\contribution[\ddagger]{Project Leader}
\contribution[\dagger]{Corresponding authors}
\correspondence{\begin{tabular}[t]{@{}l@{}}
  Jianfei Yang (\email{jianfei.yang@ntu.edu.sg}),
  Xuemeng Song (\email{songxm@sustech.edu.cn})
\end{tabular}}

\hypersetup{
  pdftitle={Res-JEPA: Residual Prediction for Latent World Modeling},
  pdfauthor={Dongao Cai, Bohan Hou, Jiahua Dong, Jiuning Gu, Xianjing Han,
             Na Zheng, Jianfei Yang, Xuemeng Song}}

\abstract{Latent world models enable visual goal-conditioned planning by predicting future latent representations conditioned on candidate action sequences. Existing latent world models typically predict complete future 
latent representations entangling persistent scene content with action-induced changes and making it less direct to focus on the changes that determine task progress. 
To address this limitation, we propose Res-JEPA, a latent world model built on residual latent
dynamics modeling, which retains the current representation and explicitly predicts action-conditioned latent residuals. To enhance action-related residual representation learning, we  introduce Dual-Residual Action Grounding and Vision-Driven Dual-Level Physical Grounding.
The former recovers executed actions from both observed latent differences and predicted
latent residuals, while the latter jointly supervises observed latent
representations and predicted residuals with
vision-derived physical states and their changes,
respectively.
Across four visual goal-conditioned planning benchmarks, Res-JEPA achieves an average success rate of $92.20\%$, with particularly strong gains in 3D object manipulation: $95.40\%$ success on OGBench-Cube, exceeding Delta-JEPA by $16.13$ percentage points.  

}

\begin{document}
\maketitle
\suppressfloats[t]

\section{Introduction}
\label{sec:introduction}

\begin{figure}[t]
    \centering
    \includegraphics[width=\columnwidth]
    {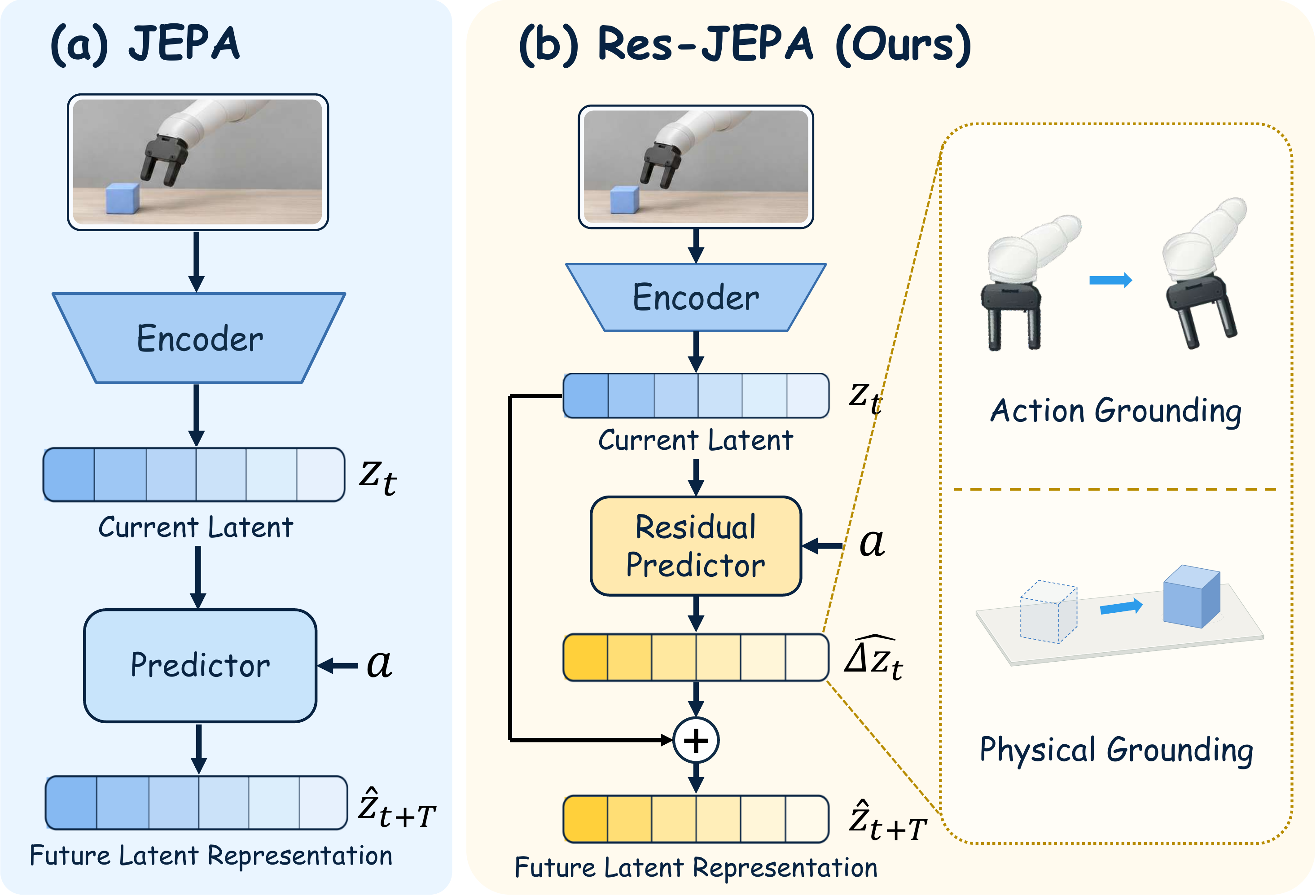}
    \caption{
    \textbf{Comparison of latent dynamics modeling.}
(a) Direct future-latent prediction.
(b) Res-JEPA explicitly predicts an
action-conditioned latent residual,
with complementary action and physical
grounding.
    }
    \label{fig:resjepa_teaser}
\end{figure}

Visual goal-conditioned planning~\cite{ebert2018visual,nair2020hierarchical,
srinivas2018upn} requires a robot to select actions that drive the observed scene toward a goal specified by an image. A world model can support this process by predicting the outcomes of candidate action sequences from the current observation, allowing the robot to select the sequence whose predicted outcome comes closest to the goal~\cite{finn2017deep,hou2026worldmodel}. Earlier visual world models~\cite{oh2015action,finn2016video,ebert2017selfsupervised,babaeizadeh2018sv2p} often predict future images directly in pixel space, requiring computationally expensive prediction of high-dimensional visual details. Latent world models~\cite{sobal2025pldm,assran2025vjepa2,zhou2025dinowm,zhang2026deltajepa,maes2026lewm} instead perform prediction in a learned representation space, avoiding the need to explicitly generate future images.

Although existing latent world models have made substantial progress, they typically predict the entire future representation $z_{t+T}$, even though the background, object appearance, and much of the scene layout often remain unchanged across adjacent observations. Consequently, action-induced changes are modeled together with largely unchanged information, without being explicitly distinguished as the prediction target. This can make it less direct for the latent dynamics model to focus on the changes that determine task progress. This motivates our residual formulation of latent dynamics. Drawing on residual learning~\cite{he2016deep,franceschi2020srvp}, we carry the current representation $z_t$ forward and explicitly predict the latent change $\widehat{\Delta z}_t$ induced by candidate actions, obtaining the predicted future representation as $\hat{z}_{t+T}=z_t+\widehat{\Delta z}_t$ (Figure~\ref{fig:resjepa_teaser}).


However, changing the prediction target to a residual alone does not ensure that the model learns changes useful for planning. A residual formulation specifies the form of prediction but does not explicitly determine which action-related information the residual should preserve. To support comparisons among candidate actions, residuals need to capture both the executed actions and the physical effects of their interactions with the environment. 
The former allows predicted changes to distinguish different actions, while the latter captures how these actions alter the environment and advance the task. We therefore propose \textbf{\mbox{Res-JEPA}}, which combines complementary action and physical supervision  {to guide latent dynamics learning.}

 {Towards this end}, we build on the action recovery mechanism in Delta-JEPA~\cite{zhang2026deltajepa}, which predicts executed actions from observed latent differences, and extend this constraint to predicted residuals. Through a shared decoder, the observed branch encourages the encoder to preserve action-related visual changes, while the predicted branch requires model-generated residuals to support the same action readout. Together with the forward prediction objective, which aligns predicted residuals with observed latent differences, the two action recovery objectives connect observed changes, predicted changes, and executed actions,  {encouraging predicted residuals to preserve action-specific information for more reliable candidate action evaluation.}


To further capture the physical consequences of interaction, we supervise current observation representations with task-relevant physical states~\cite{yan2026psgjepa} to preserve the physical conditions under which interactions occur. We further supervise predicted residuals with physical state changes, encouraging them to capture action-induced physical transitions.
These constraints complement action recovery to shape residual representations that encode both controls and their interaction outcomes. We construct the physical supervision targets from geometric information in visual observations, using depth information where needed. All auxiliary supervision is applied only during training.

We evaluate Res-JEPA on OGBench-Cube \cite{park2025ogbench}, \mbox{Push-T} \cite{chi2025diffusion}, Reacher \cite{tassa2018control}, and Two-Room \cite{sobal2025pldm}. 
Res-JEPA achieves an average success rate of $92.20\%$, exceeding the second-best method, Delta-JEPA~\cite{zhang2026deltajepa}, by $4.78$ percentage points, with a particularly large gain in 3D object manipulation (a 16.13-percentage-point improvement on OGBench-Cube). 
Overall, our main contributions are:
\begin{itemize}
    \item We propose Res-JEPA, a latent world model that explicitly predicts action-induced residual latent dynamics for visual goal-conditioned planning.
    \item We introduce complementary action and physical grounding, comprising Dual-Residual Action Grounding, which yields triangular action supervision, and Vision-Driven Dual-Level Physical Grounding, which jointly supervises observed latents and predicted residuals with vision-derived physical targets, without privileged information.
    \item Res-JEPA  achieves the highest average planning success rate across four benchmarks, with particularly strong gains in 3D object manipulation.
\end{itemize}


\section{Related work}

\paragraph{Latent world models.}
Latent world models learn action-conditioned dynamics in representation space, enabling planning and control through imagined trajectories. For example, 
PlaNet~\cite{hafner2019planet} and Dreamer~\cite{hafner2020dreamer} learn such dynamics with reconstruction-based objectives for online planning and policy learning, respectively.
Reconstruction-free approaches instead predict future embeddings, using either pretrained visual representations, as in DINO-WM~\cite{zhou2025dinowm} and V-JEPA~2-AC~\cite{assran2025vjepa2}, or jointly learned representations, as in PLDM~\cite{sobal2025pldm} and LeWM~\cite{maes2026lewm}.
However, direct next-embedding prediction entangles persistent scene information with action-induced changes.
ResWorld~\cite{zhang2026resworld} explores related residual modeling by extracting dynamic object information from temporal residuals of bird's-eye-view (BEV) scene representations.
In contrast, we develop explicit residual latent dynamics for visual goal-conditioned planning, separating persistent information from local changes and providing a shared representation for dynamics learning, action grounding, and physical grounding.

\paragraph{Action and physical grounding.}
Action and physical supervision provide complementary constraints on latent representation learning. PLDM~\cite{sobal2025pldm} and Sensorimotor World Models~\cite{ivashkov2026smwm} infer executed actions from consecutive latent representations via inverse dynamics. \mbox{Delta-JEPA}~\cite{zhang2026deltajepa} further decodes actions from latent differences, explicitly promoting action-sensitive transitions while retaining direct next-embedding prediction. Physical grounding further connects latent representations to robot states and interaction dynamics~\cite{dang2026rynnbrain,zhu2026rynnunify}. MCR~\cite{jiang2025mcr} incorporates actions and proprioception into manipulation-centric visual pretraining, while PSG-JEPA~\cite{yan2026psgjepa} grounds individual latents in robot states and latent pairs in joint-angle changes. \citet{liu2026groundedjepa} combine inverse dynamics with physical-state alignment for goal-conditioned planning. Despite their progress, existing grounding methods primarily supervise observed representations, mainly guiding visual encoder learning rather than directly constraining the dynamics predictor. 
In contrast, we jointly regularize the visual encoder and dynamics predictor through observed latent representations and predicted residuals, respectively.

\begin{figure*}[t]
    \centering
    \includegraphics[width=0.96\textwidth]{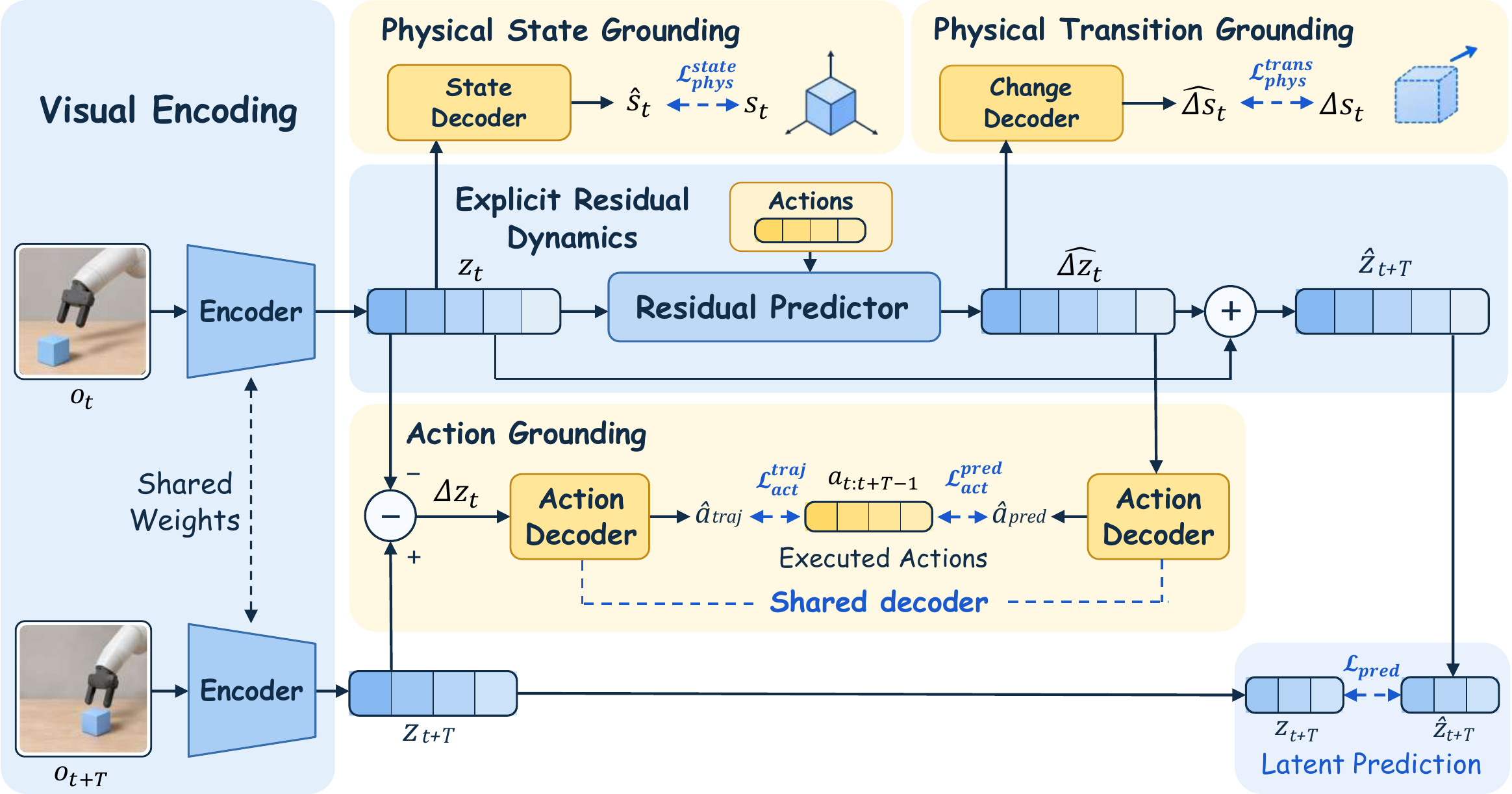}
    
\caption{
    \textbf{Overview of Res-JEPA.}
    The framework combines explicit residual latent dynamics
    with complementary action and physical grounding. {
    The figure illustrates a latent transition from
    $o_t$ to $o_{t+T}$ conditioned on $T$ actions.
    The SIGReg loss is omitted for clarity.
    }
}

    \label{fig:method_training}
\end{figure*}
\section{Method}
\label{sec:method}
This section formulates the task, presents Res-JEPA training, and describes visual goal-conditioned planning.

\subsection{Problem formulation}
We aim to learn an action-conditioned latent world model from offline trajectories for visual goal-conditioned planning. Specifically, let the training dataset $\mathcal D=\{\tau^{(i)}\}_{i=1}^{N}$ contain $N$ observation-action trajectories, where each trajectory $\tau=\{(o_t,a_t)\}_{t=1}^{L}$ consists of temporally aligned visual observations $o_t$ (RGB images, optionally with depth) and continuous actions $a_t$. Our goal is to learn a visual encoder $E_\phi$ that maps observations to latent representations and an action-conditioned residual predictor $F_\theta$ that predicts latent updates from current representations and actions. The learned model supports planning action sequences that drive an agent from an initial observation toward a goal observation.

\subsection{Res-JEPA training}
\label{sec:world_model_training}
Res-JEPA comprises three components. \textit{Residual Latent Dynamics Modeling} uses a visual encoder $E_\phi$ to encode observations and an action-conditioned residual predictor $F_\theta$ to predict action-induced latent residuals. Building on this residual dynamics model, \textit{Dual-Residual Action Grounding} and \textit{Vision-Driven Dual-Level Physical Grounding} provide complementary action and physical supervision, respectively, to guide latent dynamics learning.

\subsubsection{Residual latent dynamics modeling}
\label{sec:latent_dynamics}
Directly predicting the entire future latent representation may involve redundant reconstruction of environmental features already captured in the current representation. To avoid this redundancy, as shown in Figure~\ref{fig:method_training}, we introduce residual latent dynamics modeling, in which the current latent representation serves as an anchor and the predictor directly estimates the latent change induced by the action, thereby focusing on action-induced temporal changes rather than reconstructing the entire future representation from scratch. 
Specifically, we introduce a causal
Transformer-based~\cite{vaswani2017attention} residual
predictor $F_\theta$ to estimate the latent change  $\widehat{\Delta z}_t$ over a $T$-step prediction horizon, rather than directly predicting $z_{t+T}$:
\begin{equation}
\begin{aligned}
z_t &= E_\phi(o_t),\\
\widehat{\Delta z}_t &= F_\theta(z_{\leq t},a_{\leq t+T-1}).
\end{aligned}
\label{eq:mot_forward}
\end{equation}
Here, $E_\phi$ denotes the trainable visual encoder, while \(z_{\leq t}\) and \(a_{\leq t+T-1}\) denote the latent history up to time $t$ and the action sequence up to $t+T-1$, respectively. The $T$-step prediction horizon enables efficient latent dynamics learning.
We supervise the predicted latent residuals using an MSE loss against the target residuals:
\begin{equation}
\begin{aligned}
\hat z_{t+T}
&= \operatorname{sg}(z_t)+\widehat{\Delta z}_t,\\
\mathcal L_{\mathrm{pred}}
&=\mathbb E_t\left(
L(\hat z_{t+T},z_{t+T})
\right)\\
&=\mathbb E_t\left(
L\!\left(
\widehat{\Delta z}_t,
z_{t+T}-\operatorname{sg}(z_t)
\right)
\right),
\end{aligned}
\label{eq:pred}
\end{equation}
where $L(x,y)=\|x-y\|_2^2/n$ denotes the MSE loss, with \(n\) being the dimensionality of \(x\) and \(y\). 
To prevent direct gradient flow to the encoder through residual addition, 
we apply the stop-gradient operator
$\operatorname{sg}(\cdot)$ to $z_t$.

\subsubsection{Dual-residual action grounding}
\label{sec:action_grounding}
Prior works~\cite{agrawal2016poke,pathak2017curiosity,ivashkov2026smwm,liu2026groundedjepa,zhang2026deltajepa} focus primarily on supervising the visual encoder $E_\phi$ to produce action-discriminative latent representations. In contrast, Dual-Residual Action Grounding supervises both the visual encoder $E_\phi$ and the residual predictor $F_\theta$ through action recovery, encouraging both to preserve action-related information.

\paragraph{Observed-residual action grounding (ORAG).}
In this branch, following~\cite{zhang2026deltajepa}, we train an action decoder $G_a$ to reconstruct the executed action
sequence from the observed latent differences $\Delta z_t=z_{t+T}-z_t$,
computed solely from the two endpoint representations,
with all $T$ intermediate actions used as supervision:
\begin{equation}
\mathcal L_{\mathrm{act}}^{\mathrm{traj}}
=
\mathbb E\!\left[
L\!\left(
G_a(\Delta z_t),
\mathbf a_{t:t+T-1}
\right)
\right],
\label{eq:mot_observed_action}
\end{equation}
where $\mathbf a_{t:t+T-1}=(a_t,\ldots,a_{t+T-1})$ denotes the $T$ actions executed between $o_t$ and  $o_{t+T}$. 
$\mathcal L_{\mathrm{act}}^{\mathrm{traj}}$ encourages $E_\phi$ to encode action-relevant information.

\paragraph{Predicted-residual action grounding (PRAG).}
This branch uses the shared action decoder $G_a$ to
reconstruct the executed action sequence from predicted
latent residuals, encouraging $F_\theta$ to preserve
action-relevant information:

\begin{equation}
\mathcal L_{\mathrm{act}}^{\mathrm{pred}}
=
\mathbb E\!\left[
L\!\left(
G_a(\widehat{\Delta z}_t),
\mathbf a_{t:t+T-1}
\right)
\right].
\label{eq:mot_predicted_action}
\end{equation}
The final action-grounding loss is
\begin{equation}
\mathcal L_{\mathrm{act}}
=
\mathcal L_{\mathrm{act}}^{\mathrm{traj}}
+
\mathcal L_{\mathrm{act}}^{\mathrm{pred}}.
\label{eq:mot_action_loss}
\end{equation}
Together with the latent prediction loss
$\mathcal L_{\mathrm{pred}}$, the two action grounding
objectives establish a triangular supervision structure
among the observed latent difference $\Delta z_t$,
the predicted latent residual $\widehat{\Delta z}_t$,
and the executed action sequence
$\mathbf a_{t:t+T-1}$. This joint supervision encourages
the predicted residual to capture both the observed
latent transition and action-relevant information.

\subsubsection{Vision-driven dual-level physical grounding}
\label{sec:physical_grounding}
Learning action-related latent dynamics requires capturing not only which actions are executed but also the physical states in which interactions occur and the changes they induce~\cite{jonschkowski2015robotic,finn2016spatial,battaglia2016interaction}. To avoid relying on ground-truth physical measurements, we first introduce vision-driven physical supervision construction to derive physical cues from visual observations.
Unlike existing physical grounding methods that primarily focus on absolute physical states, we further introduce dual-branch physical grounding, comprising Physical State Grounding, which encourages latent representations to preserve task-relevant physical state information, and Physical Transition Grounding, which encourages predicted latent residuals to encode action-induced physical changes.


\paragraph{Vision-driven physical supervision construction.}
To derive physical supervision without relying on
ground-truth physical measurements, we extract
task-relevant physical cues directly from visual
observations, using object
segmentation and depth information where needed.
Details of the descriptors for different benchmarks
are provided in the experimental section.
Let $s_t$ and $\Delta s_t$ denote the independently
standardized vision-derived geometric descriptors of
task-relevant objects at time $t$ and their corresponding
changes from time $t$ to $t+T$, respectively.

\paragraph{Physical state grounding (PSG).} 
To encourage the visual encoder $E_\phi$ to encode task-relevant physical state information, we introduce a state decoder $G_s$ to recover geometric descriptors from the latent $z_t$ and optimize it with:
\begin{equation}
\mathcal L_{\mathrm{phys}}^{\mathrm{state}}
=
\mathbb E_t\!\left[
L\!\left(G_s(z_t),s_t\right)
\right].
\label{eq:mot_physical_state_loss}
\end{equation}

\paragraph{Physical transition grounding (PTG).}
To encourage the residual predictor $F_\theta$ to encode
interaction-induced physical changes, we introduce a 
physical change decoder $G_\Delta$ to recover the geometric
change descriptor from the latent residual
$\widehat{\Delta z}_t$  and
optimize it with:
\begin{equation}
\mathcal L_{\mathrm{phys}}^{\mathrm{trans}}
=
\mathbb E_t\!\left[
L\!\left(
G_\Delta(\widehat{\Delta z}_t),\Delta s_t
\right)
\right].
\label{eq:mot_physical_transition_loss}
\end{equation}
This objective encourages the 
predicted residual to encode
the physical changes induced by interactions. The combined physical grounding objective is
\begin{equation}
\mathcal L_{\mathrm{phys}}
=
\mathcal L_{\mathrm{phys}}^{\mathrm{state}}
+
\mathcal L_{\mathrm{phys}}^{\mathrm{trans}}.
\label{eq:mot_physical_loss}
\end{equation}

\begin{table*}[t]
\centering
\small
\setlength{\tabcolsep}{6pt}
\caption{{Visual goal-conditioned planning success rates.}
We report the mean $\pm$ sample standard deviation
over three planning evaluations.
}
\begin{tabular}{@{}lccccc@{}}
\toprule
Method & OGBench-Cube & Push-T & Reacher & Two-Room & Avg. \\
\midrule
LeWM~\cite{maes2026lewm}
    & $67.73\pm0.31$ & $84.40\pm1.51$
    & $82.67\pm2.60$ & $82.73\pm0.42$ & $79.38$ \\
DINO-WM~\cite{zhou2025dinowm}
    & $76.20\pm1.83$ & $75.87\pm0.81$
    & $72.00\pm1.22$ & $99.87\pm0.23$
    & $80.98$ \\
Delta-JEPA~\cite{zhang2026deltajepa}
    & $79.27\pm1.81$ & $89.07\pm1.90$
    & $81.33\pm0.50$ & $\mathbf{100.00\pm0.00}$ & $87.42$ \\
\midrule
Res-JEPA (Ours)
    & $\mathbf{95.40\pm1.20}$ & $\mathbf{89.40\pm1.60}$
    & $\mathbf{84.00\pm1.80}$ & $\mathbf{100.00\pm0.00}$
    & $\mathbf{92.20}$ \\
\bottomrule
\end{tabular}

\label{tab:exp_main_planning}
\end{table*}
\subsubsection{Joint training objective}
\label{sec:joint_objective}

We jointly optimize forward prediction, action grounding,
and physical grounding.
Following LeWM~\cite{maes2026lewm}, we additionally apply
Sketched Isotropic Gaussian Regularization
(SIGReg)~\cite{balestriero2025lejepa} to observed
embeddings to discourage representation collapse.
The complete training objective is
\begin{equation}
\mathcal L
=
\mathcal L_{\mathrm{pred}}
+
\lambda_a\mathcal L_{\mathrm{act}}
+
\lambda_p\mathcal L_{\mathrm{phys}}
+
\lambda_{\mathrm{SIG}}\mathcal L_{\mathrm{SIGReg}}.
\label{eq:mot_joint_objective}
\end{equation}
Here, $\lambda_a$ and $\lambda_p$ weight the action
and physical objectives, respectively, and
$\lambda_{\mathrm{SIG}}$ weights the embedding regularizer.


\subsection{Visual goal-conditioned planning}
\label{sec:planning}
Once the model is trained, we perform visual
goal-conditioned planning in the learned latent space.
Given a current RGB observation $o^{\mathrm{cur}}$
and a goal image $o^g$, we seek an action sequence
that drives the environment toward the goal within
a limited action budget. Towards this end, we first use the visual encoder $E_\phi$ to map the current and
goal observations to their latent representations:
\begin{equation}
z_0=E_\phi(o^{\mathrm{cur}}),
\qquad
z_g=E_\phi(o^g).
\label{eq:mot_planning_encoding}
\end{equation}

Then given a candidate action sequence
$\mathbf a=(a_0,\ldots,a_{H-1})$ over a planning
horizon of $H$ observation intervals, where each $a_k$
consists of $T$ consecutive control actions, we
autoregressively predict the terminal latent
representation without executing the actions
in the environment. Starting from $\hat z_0=z_0$,
we iteratively predict:
\begin{equation}
\hat z_{k+1}(\mathbf a)
=
\hat z_k(\mathbf a)
+
\widehat{\Delta z}_k(\mathbf a), \ \ \  k=0,\ldots,H-1,
\label{eq:mot_rollout}
\end{equation}
where $\widehat{\Delta z}_k(\mathbf a)$ denotes the
predicted latent residual at step $k$, conditioned on the current action chunk $a_k$ and the previously predicted latent representation $\hat z_k(\mathbf a)$.

Finally, we select the candidate sequence whose predicted terminal representation $\hat z_H(\mathbf a)$ is closest to the goal representation $z_g$~\cite[cf.][]{hou2025fire}:
\begin{equation}
\mathbf a^\star
=
\arg\min_{\mathbf a}
\left\|
\hat z_H(\mathbf a)-z_g
\right\|_2^2.
\label{eq:mot_planning_objective}
\end{equation}
Since the quality of a sampled candidate action sequence is
not guaranteed, we follow LeWM~\cite{maes2026lewm}
and adopt a model predictive control (MPC) strategy~\cite{chua2018pets,hansen2022tdmpc},
selecting only the first $K$ action chunks of the
selected sequence for execution and replanning based
on the updated RGB observation~\cite[cf.][]{hou2026interlv},
until the action budget is exhausted. To obtain candidate action sequences at each planning
step, we adopt the
cross-entropy method (CEM)~\cite{deboer2005cem},
which iteratively refines the sampling distribution within each planning step
based on low-cost candidate action sequences.

\begin{table*}[t]
\centering
\footnotesize
\smallskip
\setlength{\tabcolsep}{2pt}
\caption{{Ablation results in terms of planning success rates (\%).} Cube denotes OGBench-Cube. $\Delta$ indicates explicit residual prediction.
}
\begin{tabular*}{\textwidth}{@{\extracolsep{\fill}}lcccccrrrrr@{}}
\toprule
Variant & $\Delta$ & ORAG & PRAG & PSG & PTG
    & Cube & Push-T & Reacher & Two-Room & Avg. \\
\midrule
Res-JEPA (Full)
    & \abYes & \abYes & \abYes & \abYes & \abYes
    & \textbf{95.40} & 89.40 & \textbf{84.00} & \textbf{100.00}
    & \textbf{92.20} \\
\midrule
Direct
    & \abNo & \abYes & \abYes & \abYes & \abYes
    & 80.53 & 78.73 & 71.53 & 99.60 & 82.60 \\
Direct (w/o PRAG \& PTG)    & \abNo & \abYes & \abNo & \abYes & \abNo
    & 81.93 & \textbf{92.40} & 81.80 & 99.07 & 88.80 \\
Res-JEPA (w/o PRAG \& PTG)
    & \abYes & \abYes & \abNo & \abYes & \abNo
    & 82.73 & 92.20 & 82.20 & 98.87 & 89.00 \\
\midrule
w/o ORAG
    & \abYes & \abNo & \abYes & \abYes & \abYes
    & 94.13 & 83.67 & 81.53 & 99.93 & 89.82 \\
w/o PRAG
    & \abYes & \abYes & \abNo & \abYes & \abYes
    & 90.87 & 91.40 & 81.67 & 99.80 & 90.94 \\
w/o ORAG \& PRAG
    & \abYes & \abNo & \abNo & \abYes & \abYes
    & 89.47 & 87.13 & 81.53
    & \textbf{100.00} & 89.53 \\
\midrule
w/o PSG
    & \abYes & \abYes & \abYes & \abNo & \abYes
    & 90.73 & 83.73 & 83.00 & 99.87 & 89.33 \\
w/o PTG
    & \abYes & \abYes & \abYes & \abYes & \abNo
    & 84.07 & 91.07 & 81.13 & 99.93 & 89.05 \\
w/o PSG \& PTG
    & \abYes & \abYes & \abYes & \abNo & \abNo
    & 81.93 & 84.73 & 81.13 & 97.93 & 86.43 \\
\bottomrule
\end{tabular*}

\label{tab:ablation}
\end{table*}

\section{Experiments}
\label{sec:experiments}

\providecommand{\cmark}{\ensuremath{\checkmark}}
\providecommand{\xmark}{\ensuremath{\times}}
\providecommand{\abYes}{\cmark}
\providecommand{\abNo}{\xmark}

\subsection{Experimental setup}
\label{sec:exp_setup}

\paragraph{Benchmarks.}
We evaluate Res-JEPA on four continuous-control
benchmarks used in LeWM \cite{maes2026lewm},
covering diverse agent-environment interactions
and enabling visual goal-conditioned planning:
\textbf{OGBench-Cube} \cite{park2025ogbench}, a robotic
arm picks up and places a single cube at a target position in 3D; 
\textbf{Push-T}~\cite{chi2025diffusion,florence2021implicit}, a planar pusher physically pushes a T-shaped
block to a target pose;
\textbf{Reacher}~\cite{tassa2018control}, a two-joint planar arm is controlled to reach
a target configuration; and
\textbf{Two-Room}~\cite{sobal2025pldm}, an agent navigates
between two rooms through a doorway to reach a target location. 

\paragraph{Baselines.}
We compare Res-JEPA with three representative world models.
\emph{LeWM}~\cite{maes2026lewm} serves as our architectural
baseline, as Res-JEPA builds upon its
framework that jointly learns a visual encoder and
an action-conditioned dynamics predictor. 
\emph{DINO-WM}~\cite{zhou2025dinowm} provides a
contrasting approach, learning dynamics over frozen
pretrained visual features rather than jointly learning
visual representations.
\emph{Delta-JEPA}~\cite{zhang2026deltajepa} extends
LeWM by introducing a latent difference action decoder
to reconstruct executed actions from observed latent
differences.

\paragraph{Implementation.}
Following LeWM~\cite{maes2026lewm}, we employ a ViT-Tiny
visual encoder $E_\phi$~\cite{dosovitskiy2021vit} with 192-dimensional latent
representations and a six-layer causal Transformer
as the action-conditioned predictor $F_\theta$.
We implement the shared action decoder $G_a$ using a three-layer noncausal Transformer to allow interactions among action queries. The physical decoders  $G_s$ and $G_\Delta$  each consist of a single linear layer.
We train the model for
10 epochs with a batch size of 128 and use
the final-epoch checkpoint for evaluation.
For vision-driven physical grounding, we construct benchmark-specific physical supervision targets. 
For OGBench-Cube, we use the Segment Anything
Model (SAM)~\cite{carion2026sam3} to segment the cube in each observation and apply the resulting mask to the depth map to estimate its 3D position.
For Push-T, we extract the image-plane positions of the pusher and block, the block orientation, and their relative geometric configuration from each observation.
For Reacher, we extract fingertip positions in image coordinates from each observation, while for Two-Room, we extract agent positions from RGB observations. Across all benchmarks, we set
$\lambda_a=\lambda_p=3$ and
$\lambda_{\mathrm{SIG}}=0.01$,
with unit weight on the latent prediction loss.

\paragraph{Planning.}
We follow the CEM-based latent planning configuration
of LeWM~\cite{maes2026lewm}.
At each iteration, CEM samples 300 candidate action
sequences and retains the top 30 as elites to
update the sampling distribution.
We use 10 CEM iterations for OGBench-Cube,
Reacher, and Two-Room and 30 for Push-T. 
Each candidate sequence consists of five action
chunks, each spanning five environment steps,
yielding a 25-step planning horizon. 
The entire optimized sequence is executed before
replanning from the updated observation, with a
maximum episode budget of 50 environment steps.
We measure success rates over 500 matched
start--goal cases per evaluation run. The success criteria and implementation details are provided in the supplementary material.

\subsection{Goal-conditioned planning performance}
\label{sec:exp_planning}
Table~\ref{tab:exp_main_planning} summarizes the planning
success rates\footnote{We reproduce DINO-WM on each benchmark,
evaluate LeWM using its released checkpoints, and report
the results of Delta-JEPA from its original paper, as its
code and implementation are not publicly available.}. As can be seen, Res-JEPA achieves the highest four-task
average success rate of $92.20\%$, outperforming LeWM
and Delta-JEPA by $12.82$ and $4.78$ percentage points,
respectively, demonstrating its effectiveness in visual
goal-conditioned planning.
In particular, the largest gains are observed on OGBench-Cube,
where Res-JEPA achieves a $95.40\%$ success rate,
exceeding the two baselines by $27.67$ and $16.13$ points,
respectively. It also achieves the best results on Push-T
and Reacher, while matching Delta-JEPA's 100\% success rate
on Two-Room.
The gain on Cube highlights the benefit of modeling
action-related changes. In this task, planning requires predicting object
motion in 3D induced by robot interactions, while
much of the visual scene remains unchanged. 
By explicitly predicting latent residuals and retaining
the current representation as the reference, Res-JEPA
preserves existing scene information while modeling
the changes induced by robot interactions.
The action and physical grounding further align predicted
residuals with the executed actions and the resulting
object motion, thereby improving planning performance.

\subsection{Ablation study}
\label{sec:exp_design}

\paragraph{RQ1: How does residual prediction interact
with the corresponding supervision?}
We vary the prediction parameterization and jointly
enable or disable PRAG and PTG, which provide grounding
supervision for predicted residuals, while keeping ORAG
and PSG enabled. The Direct variant predicts the future latent representation without explicitly
modeling a residual, while retaining the corresponding
grounding objectives. Implementation details are in the supplementary material.
As shown in Table~\ref{tab:ablation},
 with PRAG and PTG enabled,
Res-JEPA achieves an average success rate of $92.20\%$,
substantially outperforming Direct ($82.60\%$). 
Without PRAG and PTG, however, the two variants perform
similarly (89.00\% for Res-JEPA vs. 88.80\% for Direct).
This indicates that explicit residual prediction
brings substantial benefits when coupled with
PRAG and PTG, which provide explicit supervision
for predicted residuals. 
Interestingly, removing PRAG and PTG improves Direct,
suggesting that residual-specific supervision is beneficial
primarily with explicit residual prediction.

\paragraph{RQ2: How do action grounding objectives contribute to planning?}
As shown in Table~\ref{tab:ablation}, removing both ORAG and PRAG reduces the average success rate from $92.20\%$ to $89.53\%$, while removing them individually lowers it to $89.82\%$ and $90.94\%$, respectively. Their contribution is particularly evident on Cube, where jointly removing both objectives causes a $5.93$-point drop.  This reflects the complementary roles of ORAG and PRAG: ORAG shapes observed latent differences to retain action information, providing action-related targets for dynamics learning, while PRAG encourages predicted residuals to preserve the corresponding control information.  

\paragraph{RQ3: How do physical grounding objectives contribute to planning?}
Removing both PSG and PTG reduces the average success rate from $92.20\%$ to $86.43\%$, while removing them individually lowers it to $89.33\%$ and $89.05\%$, respectively. These results highlight the complementary roles of the two objectives: PSG preserves task-relevant physical state information, while PTG grounds predicted residuals in action-induced physical changes. They complement action grounding by linking action-related representations to their physical consequences.

\subsection{World model analysis}
\label{sec:exp_dynamics}

\paragraph{World-state understanding.}
To assess how well the learned representations preserve world-state information, we evaluate LeWM, a representative latent world model; Delta-JEPA, a 
related action-aware latent dynamics model; and Res-JEPA on OGBench-Cube and Push-T. 
For each benchmark, we freeze the trained models
and train independent linear probes~\cite{alain2017probes} to recover executed
actions, current physical states, and action-induced
physical transitions. For probe training, we split
each benchmark dataset by episode into
training (80\%), validation (10\%), and test (10\%)
subsets. 
 For all models, physical states are decoded
from $z_t$. For action and physical transition
decoding, we use $\widehat{\Delta z}_t$ for Res-JEPA
and $\hat z_{t+T}-z_t$ for LeWM and Delta-JEPA.

The physical quantities vary across benchmarks. On OGBench-Cube, we decode the 3D positions of the cube and robot end-effector as physical states, and their displacements as physical transitions. On Push-T, we decode the positions of the pusher and block, together with the block orientation,
as physical states, and their displacements and the block's rotation changes as physical transitions. 
All models are evaluated on matched samples
from the test set.
We measure action decoding using normalized root-mean-square error (nRMSE), position and displacement decoding using root-mean-square error (RMSE), and orientation decoding using mean absolute error (MAE).  
As shown in Table~\ref{tab:world_state_readout}, Res-JEPA consistently outperforms both baselines in decoding executed actions, physical states, and physical transitions across both benchmarks.

\begin{table}[t]
\centering
\caption{
World-state decoding performance on OGBench-Cube
and Push-T. Gray and blue rows correspond to inputs $z_t$ and
$\hat z_{t+T}-z_t$ (or $\widehat{\Delta z}_t$ for Res-JEPA),
respectively.
}
\label{tab:world_state_readout}
\small
\setlength{\tabcolsep}{2pt}
\renewcommand{\arraystretch}{1.08}
\resizebox{\columnwidth}{!}{%
\begin{tabular}{@{}llrrr@{}}
\toprule
Target & Metric $\downarrow$
    & LeWM & Delta-JEPA & Res-JEPA \\
\midrule
\multicolumn{5}{@{}l}{\textit{OGBench-Cube}} \\

\rowcolor{gray!12}
Cube position & RMSE (mm)
    & 16.913 & 35.541 & \textbf{5.444} \\
\rowcolor{gray!12}
End-effector position & RMSE (mm)
    & 27.768 & 6.900 & \textbf{4.527} \\

\addlinespace[3pt]
\rowcolor{blue!8}
Action & nRMSE
    & 0.698 & 0.661 & \textbf{0.431} \\
\rowcolor{blue!8}
Cube displacement & RMSE (mm)
    & 12.655 & 19.144 & \textbf{3.983} \\
\rowcolor{blue!8}
End-effector displacement & RMSE (mm)
    & 23.184 & 5.896 & \textbf{4.132} \\

\midrule
\multicolumn{5}{@{}l}{\textit{Push-T}} \\

\rowcolor{gray!12}
Block position & RMSE (px)
    & 12.309 & 19.012 & \textbf{3.517} \\
\rowcolor{gray!12}
Pusher position & RMSE (px)
    & 27.282 & 12.916 & \textbf{8.885} \\
\rowcolor{gray!12}
Block orientation & MAE ($^\circ$)
    & 5.364 & 16.120 & \textbf{1.114} \\

\addlinespace[3pt]
\rowcolor{blue!8}
Action & nRMSE
    & 0.477 & 0.408 & \textbf{0.102} \\
\rowcolor{blue!8}
Block translation & RMSE (px)
    & 7.074 & 7.932 & \textbf{4.375} \\
\rowcolor{blue!8}
Pusher displacement & RMSE (px)
    & 15.598 & 6.430 & \textbf{3.113} \\
\rowcolor{blue!8}
Block rotation change & MAE ($^\circ$)
    & 5.898 & 7.184 & \textbf{2.679} \\

\bottomrule
\end{tabular}%
}
\end{table}

\paragraph{Nearby action discrimination.} We examine whether predicted latent changes can distinguish actions with small differences but distinct physical outcomes. Specifically, we execute multiple candidate action sequences from each initial state in the simulator and obtain 512 pairs on OGBench-Cube and 411 pairs on Push-T based on action-space similarity and physical outcome differences.
For each pair, we use the frozen world model to
predict the latent changes induced by the two actions
separately. We then apply the same frozen linear probes from the preceding experiment to recover
the actions and physical transitions from each
prediction. We compute the differences between the
two decoded outputs and compare them against the
corresponding ground-truth differences in the actual actions and
simulator-observed physical transitions.
As shown in Table~\ref{tab:action_discrimination},
Res-JEPA achieves the lowest errors across all seven
metrics, indicating that its predicted
latent changes better preserve action differences
and their resulting physical consequences.

\begin{table}[t]
\centering
\caption{
Nearby action discrimination on OGBench-Cube
and Push-T (input:
$\hat{z}_{t+T}-z_t$, or $\widehat{\Delta z}_t$
for Res-JEPA). 
$\Delta$-metrics measure pairwise differences
induced by nearby actions.
}
\label{tab:action_discrimination}
\small
\setlength{\tabcolsep}{2pt}
\renewcommand{\arraystretch}{1.08}
\resizebox{\columnwidth}{!}{%
\begin{tabular}{@{}llrrr@{}}
\toprule
Target & Metric $\downarrow$
    & LeWM & Delta-JEPA & Res-JEPA \\
\midrule
\multicolumn{5}{@{}l}{\textit{OGBench-Cube}} \\

\rowcolor{blue!8}
$\Delta$ Action & nRMSE
    & 0.089 & 0.087 & \textbf{0.081} \\
\rowcolor{blue!8}
$\Delta$ Cube displacement & RMSE (mm)
    & 1.239 & 1.355 & \textbf{0.730} \\
\rowcolor{blue!8}
$\Delta$ End-effector displacement & RMSE (mm)
    & 1.393 & 0.850 & \textbf{0.787} \\

\midrule
\multicolumn{5}{@{}l}{\textit{Push-T}} \\

\rowcolor{blue!8}
$\Delta$ Action & nRMSE
    & 0.047 & 0.035 & \textbf{0.018} \\
\rowcolor{blue!8}
$\Delta$ Block translation & RMSE (px)
    & 1.501 & 1.598 & \textbf{1.383} \\
\rowcolor{blue!8}
$\Delta$ Pusher displacement & RMSE (px)
    & 2.008 & 0.819 & \textbf{0.559} \\
\rowcolor{blue!8}
$\Delta$ Block rotation & MAE ($^\circ$)
    & 1.129 & 1.453 & \textbf{0.623} \\

\bottomrule
\end{tabular}%
}
\end{table}

\begin{table}[t]
\centering
\caption{Candidate selection performance on OGBench-Cube, averaged over 128 histories and eight candidate-generation seeds.
}
\label{tab:cube_action_selection}
\small
\setlength{\tabcolsep}{3.5pt}
\renewcommand{\arraystretch}{1.08}
\resizebox{\columnwidth}{!}{
\begin{tabular}{@{}lccc@{}}
\toprule
Metric (mm) $\downarrow$ & LeWM & Delta-JEPA & Res-JEPA \\
\midrule
Selected-action regret 
    & 32.019 & 40.418 & \textbf{15.507} \\
Top-5 mean ground-truth cost
    & 53.614 & 59.753 & \textbf{43.170} \\
Top-10 mean ground-truth cost
    & 59.661 & 63.344 & \textbf{49.883} \\
\bottomrule
\end{tabular}
}
\end{table}

\begin{figure*}[t]
    \centering
    \includegraphics[width=\textwidth]{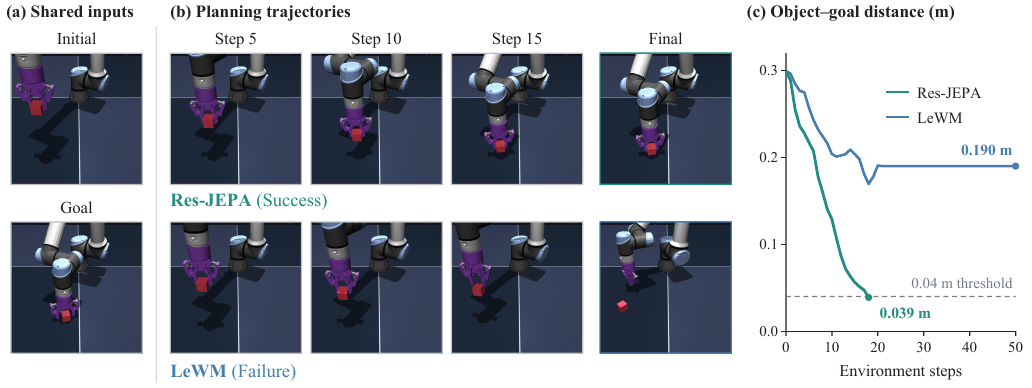}
    \caption{
    Goal-conditioned execution on OGBench-Cube.
    Both models start from the same initial state
    and visual goal. Frames show execution at
    steps 5, 10, and 15, followed by each model's
    final state. The curves track the measured
    object--goal distance. Res-JEPA succeeds
    at step 18 (0.039 m), while LeWM ends at
    step 50 (0.190 m). The dashed line marks
    the 0.04 m success threshold.
    }
    \label{fig:cube_planning_caseB}
\end{figure*}

\begin{figure}[t]
    \centering
    \includegraphics[width=\columnwidth]
    {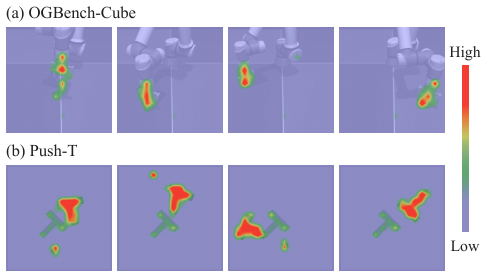}
    \caption{
    Spatial attention visualization of Res-JEPA's visual
    encoder on OGBench-Cube and Push-T. } 
    \label{fig:encoder_attention}
\end{figure}

\paragraph{Candidate selection quality.}
We further compare LeWM, Delta-JEPA, and Res-JEPA in candidate action selection. 
For each initial state and visual goal, each model generates 16 candidate sequences via CEM, forming a shared bank of 48 candidates. All three models rank the shared candidates using the MSE between their predicted terminal latents and the encoded goal representation. We obtain each candidate's ground-truth cost by executing it in the simulator and measuring the resulting cube-to-goal distance.

We adopt three evaluation metrics: selected-action regret, defined as the difference between the selected candidate's ground-truth cost and the minimum cost in the candidate bank, and the mean ground-truth costs of the top-5 and top-10 ranked candidates. 
As shown in Table~\ref{tab:cube_action_selection}, Res-JEPA achieves the lowest selected-action regret on OGBench-Cube, reducing it by 51.6\% and 61.6\% compared with LeWM and Delta-JEPA, respectively. It also achieves the lowest mean ground-truth costs for both the top-5 and top-10 selected candidates. These results demonstrate that Res-JEPA better identifies promising action sequences.

\paragraph{Goal-conditioned planning.}
We visualize the goal-conditioned execution
of Res-JEPA and LeWM on OGBench-Cube.
As shown in Figure~\ref{fig:cube_planning_caseB},
LeWM initially moves the cube closer to the goal
but fails to complete the task within the 50-step
episode budget, with the object--goal distance
remaining above the success threshold.
In contrast, Res-JEPA steadily reduces the
object--goal distance and successfully completes
the task within 18 environment steps,
demonstrating more effective goal-directed control.

\paragraph{Encoder attention visualization.}
We visualize the spatial attention patterns of
Res-JEPA's ViT-Tiny visual encoder on OGBench-Cube and Push-T.
Specifically, we extract class-token-to-patch
attention from intermediate Transformer blocks
(layers 4--7), average the attention weights across
heads and layers, and map the resulting scores onto
the input images to generate spatial heatmaps. As shown in Figure~\ref{fig:encoder_attention},
the attention maps highlight the robot end-effector
and nearby interaction regions on OGBench-Cube,
as well as the block and pusher on Push-T.
These visualizations suggest that the learned encoder focuses on regions relevant to the manipulation tasks.

\section{Conclusion}
\label{sec:conclusion}
In this work, we propose Res-JEPA to address a key limitation of existing latent world models: predicting complete future representations entangles persistent scene content with action-induced changes, rather than explicitly modeling task-relevant changes. To guide residual learning, we introduce Dual-Residual Action Grounding and Vision-Driven Dual-Level Physical Grounding, which provide complementary action and physical supervision, respectively. 
Extensive experiments across four visual goal-conditioned planning benchmarks demonstrate the superiority of Res-JEPA over existing methods. Ablation studies validate the contributions of residual latent dynamics and the grounding objectives, with physical grounding providing additional benefits beyond action supervision. Further analyses demonstrate that Res-JEPA achieves better world-state understanding, more discriminative action representations, and more effective candidate action selection.

\section*{LLM Usage Statement}

We used OpenAI ChatGPT to assist with research
discussions, literature exploration, manuscript
structuring, drafting, and language refinement.
ChatGPT also assisted with figure design and layout
refinement. OpenAI Codex was used to assist with code
implementation, debugging, data preprocessing, and
the development of experimental evaluation and
analysis scripts. All AI-assisted content was
reviewed and revised by the authors, who take full
responsibility for the methodology, experimental
results, citations, and scientific claims.

\bibliographystyle{assets/plainnat}
\bibliography{main}

@inproceedings{hafner2019planet,
  title={Learning Latent Dynamics for Planning from Pixels},
  author={Hafner, Danijar and Lillicrap, Timothy and Fischer, Ian and Villegas, Ruben and Ha, David and Lee, Honglak and Davidson, James},
  booktitle={International Conference on Machine Learning, {ICML}},
  pages={2555--2565},
  year={2019}
}

@inproceedings{hafner2020dreamer,
  author       = {Danijar Hafner and
                  Timothy P. Lillicrap and
                  Jimmy Ba and
                  Mohammad Norouzi},
  title        = {Dream to Control: Learning Behaviors by Latent Imagination},
  booktitle    = {International Conference on Learning Representations, {ICLR}},
  year         = {2020}
}

@inproceedings{zhou2025dinowm,
  author       = {Gaoyue Zhou and
                  Hengkai Pan and
                  Yann LeCun and
                  Lerrel Pinto},
  title        = {{DINO-WM}: World Models on Pre-trained Visual Features enable Zero-shot
                  Planning},
  booktitle    = {International Conference on Machine Learning, {ICML}},
  pages = 	 {79115--79135},
  year         = {2025}
}

@article{assran2025vjepa2,
  author       = {Mido Assran and
                  Adrien Bardes and
                  David Fan and
                  Quentin Garrido and
                  Russell Howes and
                  Mojtaba Komeili and
                  Matthew J. Muckley and
                  Ammar Rizvi and
                  Claire Roberts and
                  Koustuv Sinha and
                  Artem Zholus and
                  Sergio Arnaud and
                  Abha Gejji and
                  Ada Martin and
                  Francois Robert Hogan and
                  Daniel Dugas and
                  Piotr Bojanowski and
                  Vasil Khalidov and
                  Patrick Labatut and
                  Francisco Massa and
                  Marc Szafraniec and
                  Kapil Krishnakumar and
                  Yong Li and
                  Xiaodong Ma and
                  Sarath Chandar and
                  Franziska Meier and
                  Yann LeCun and
                  Michael Rabbat and
                  Nicolas Ballas},
  title        = {{V-JEPA} 2: Self-Supervised Video Models Enable Understanding, Prediction
                  and Planning},
  journal      = {CoRR},
  volume       = {abs/2506.09985},
  year         = {2025}
}

@inproceedings{sobal2025pldm,
  author       = {Uladzislau Sobal and
                  Wancong Zhang and
                  Kyunghyun Cho and
                  Randall Balestriero and
                  Tim G. J. Rudner and
                  Yann LeCun},
  title        = {Learning from Reward-Free Offline Data: {A} Case for Planning with
                  Latent Dynamics Models},
  booktitle    = {Advances in Neural Information Processing Systems},
  year         = {2025}
}

@article{maes2026lewm,
  author       = {Lucas Maes and
                  Quentin Le Lidec and
                  Damien Scieur and
                  Yann LeCun and
                  Randall Balestriero},
  title        = {{LeWorldModel}: Stable End-to-End Joint-Embedding Predictive Architecture
                  from Pixels},
  journal      = {CoRR},
  volume       = {abs/2603.19312},
  year         = {2026}
}

@inproceedings{zhang2026resworld,
  author       = {Jinqing Zhang and
                  Zehua Fu and
                  Zelin Xu and
                  Wenying Dai and
                  Qingjie Liu and
                  Yunhong Wang},
  title        = {{ResWorld}: Temporal Residual World Model for End-to-End Autonomous
                  Driving},
  booktitle    = {International Conference on Learning Representations, {ICLR}},
  year         = {2026}
}

@article{ivashkov2026smwm,
  author       = {Petr Ivashkov and
                  Randall Balestriero and
                  Bernhard Sch{\"{o}}lkopf},
  title        = {Sensorimotor World Models: Perception for Action via Inverse Dynamics},
  journal      = {CoRR},
  volume       = {abs/2606.20104},
  year         = {2026}
}

@article{zhang2026deltajepa,
  author       = {Zhenghao Zhang and
                  Yuanxiang Wang and
                  Zhenyu Guan and
                  Yujia Yang and
                  Bingkang Shi and
                  Tianyu Zong and
                  Hongzhu Yi and
                  Guoqing Chao and
                  Xingchen Chen and
                  Tiankun Yang and
                  Chenxi Bao and
                  Tao Yu and
                  Jingjing Zhou and
                  Jungang Xu},
  title        = {{Delta-JEPA}: Learning Action-Sensitive World Models via Latent Difference
                  Decoding},
  journal      = {CoRR},
  volume       = {abs/2606.31232},
  year         = {2026}
}

@inproceedings{jiang2025mcr,
  author       = {Guangqi Jiang and
                  Yifei Sun and
                  Tao Huang and
                  Huanyu Li and
                  Yongyuan Liang and
                  Huazhe Xu},
  title        = {Robots Pre-train Robots: Manipulation-Centric Robotic Representation
                  from Large-Scale Robot Datasets},
  booktitle    = {International Conference on Learning Representations, {ICLR}},
  year         = {2025}
}

@article{yan2026psgjepa,
  author       = {Haodong Yan and
                  Jiaguan Zhu and
                  Mingyuan Jia and
                  Ruiqing Yin and
                  Junjie He and
                  Zhide Zhong and
                  Junfeng Li and
                  Jinxuan Lu and
                  Hengtao Li and
                  Tianran Zhang and
                  Jiayi Chen and
                  Wenxuan Song and
                  Wen Chen and
                  Yuxiang Gao and
                  Haoang Li},
  title        = {Is Forward Prediction Enough? {Physical} State Grounding for {JEPA}
                  World Models},
  journal      = {CoRR},
  volume       = {abs/2608.06799},
  year         = {2026}
}

@article{liu2026groundedjepa,
  author       = {Muyuan Liu and
                  Yue Huang and
                  Zheng Liang and
                  Xiang Gao},
  title        = {Toward Physically Grounded {JEPA} World Models for Goal-Conditioned
                  Robotic Planning},
  journal      = {CoRR},
  volume       = {abs/2609.03565},
  year         = {2026}
}

@article{balestriero2025lejepa,
  author       = {Randall Balestriero and
                  Yann LeCun},
  title        = {{LeJEPA}: Provable and Scalable Self-Supervised Learning Without the
                  Heuristics},
  journal      = {CoRR},
  volume       = {abs/2511.08544},
  year         = {2025}
}

@inproceedings{park2025ogbench,
  author       = {Seohong Park and
                  Kevin Frans and
                  Benjamin Eysenbach and
                  Sergey Levine},
  title        = {{OGBench}: Benchmarking Offline Goal-Conditioned {RL}},
  booktitle    = {International Conference on Learning Representations, {ICLR}},
  year         = {2025}
}

@article{chi2025diffusion,
  title={Diffusion policy: Visuomotor policy learning via action diffusion},
  author={Chi, Cheng and Xu, Zhenjia and Feng, Siyuan and Cousineau, Eric and Du, Yilun and Burchfiel, Benjamin and Tedrake, Russ and Song, Shuran},
  journal={The International Journal of Robotics Research},
  volume={44},
  number={10-11},
  pages={1684--1704},
  year={2025}
}

@article{tassa2018control,
  author       = {Yuval Tassa and
                  Yotam Doron and
                  Alistair Muldal and
                  Tom Erez and
                  Yazhe Li and
                  Diego de Las Casas and
                  David Budden and
                  Abbas Abdolmaleki and
                  Josh Merel and
                  Andrew Lefrancq and
                  Timothy P. Lillicrap and
                  Martin A. Riedmiller},
  title        = {{DeepMind} Control Suite},
  journal      = {CoRR},
  volume       = {abs/1801.00690},
  year         = {2018}
}

@article{deboer2005cem,
  author       = {Pieter{-}Tjerk de Boer and
                  Dirk P. Kroese and
                  Shie Mannor and
                  Reuven Y. Rubinstein},
  title        = {A Tutorial on the Cross-Entropy Method},
  journal      = {Ann. Oper. Res.},
  volume       = {134},
  number       = {1},
  pages        = {19--67},
  year         = {2005}
}

@inproceedings{he2016deep,
  author       = {Kaiming He and
                  Xiangyu Zhang and
                  Shaoqing Ren and
                  Jian Sun},
  title        = {Deep Residual Learning for Image Recognition},
  booktitle    = {Proceedings of the IEEE Conference on Computer Vision and Pattern Recognition ({CVPR})},
  pages        = {770--778},
  year         = {2016}
}

@inproceedings{carion2026sam3,
  author       = {Nicolas Carion and
                  Laura Gustafson and
                  Yuan{-}Ting Hu and
                  Shoubhik Debnath and
                  Ronghang Hu and
                  Didac Suris Coll{-}Vinent and
                  Chaitanya Ryali and
                  Kalyan Vasudev Alwala and
                  Haitham Khedr and
                  Andrew Huang and
                  Jie Lei and
                  Tengyu Ma and
                  Baishan Guo and
                  Arpit Kalla and
                  Markus Marks and
                  Joseph Greer and
                  Meng Wang and
                  Peize Sun and
                  Roman R{\"{a}}dle and
                  Triantafyllos Afouras and
                  Effrosyni Mavroudi and
                  Katherine Xu and
                  Tsung{-}Han Wu and
                  Yu Zhou and
                  Liliane Momeni and
                  Rishi Hazra and
                  Shuangrui Ding and
                  Sagar Vaze and
                  Francois Porcher and
                  Feng Li and
                  Siyuan Li and
                  Aishwarya Kamath and
                  Ho Kei Cheng and
                  Piotr Doll{\'{a}}r and
                  Nikhila Ravi and
                  Kate Saenko and
                  Pengchuan Zhang and
                  Christoph Feichtenhofer},
  title        = {{SAM} 3: Segment Anything with Concepts},
  booktitle    = {International Conference on Learning Representations,
                  {ICLR}},
  year         = {2026}
}

@inproceedings{dosovitskiy2021vit,
  author       = {Alexey Dosovitskiy and
                  Lucas Beyer and
                  Alexander Kolesnikov and
                  Dirk Weissenborn and
                  Xiaohua Zhai and
                  Thomas Unterthiner and
                  Mostafa Dehghani and
                  Matthias Minderer and
                  Georg Heigold and
                  Sylvain Gelly and
                  Jakob Uszkoreit and
                  Neil Houlsby},
  title        = {An Image is Worth 16x16 Words: Transformers for Image Recognition
                  at Scale},
  booktitle    = {International Conference on Learning Representations, {ICLR}},
  year         = {2021}
}

@inproceedings{alain2017probes,
  author       = {Guillaume Alain and
                  Yoshua Bengio},
  title        = {Understanding intermediate layers using linear classifier probes},
  booktitle    = {International Conference on Learning Representations, {ICLR}, Workshop Track Proceedings},
  year         = {2017}
}

@inproceedings{oh2015action,
  author       = {Junhyuk Oh and
                  Xiaoxiao Guo and
                  Honglak Lee and
                  Richard L. Lewis and
                  Satinder Singh},
  title        = {Action-Conditional Video Prediction using Deep Networks in {Atari} Games},
  booktitle    = {Advances in Neural Information Processing Systems},
  pages        = {2863--2871},
  year         = {2015}
}

@inproceedings{finn2016video,
  author       = {Chelsea Finn and
                  Ian J. Goodfellow and
                  Sergey Levine},
  title        = {Unsupervised Learning for Physical Interaction through Video Prediction},
  booktitle    = {Advances in Neural Information Processing Systems},
  pages        = {64--72},
  year         = {2016}
}

@article{oberweger2026pointlewm,
  author={Oberweger, Fabio F and Schwingshackl, Michael and Murschitz, Markus},
  title={Does Latent Planning Survive Point Clouds? Action-Conditioned {JEPA} World Models for Geometric Observations and Goals},
  journal={arXiv preprint arXiv:2608.29434},
  year={2026}
}

@article{ebert2018visual,
  author       = {Frederik Ebert and
                  Chelsea Finn and
                  Sudeep Dasari and
                  Annie Xie and
                  Alex X. Lee and
                  Sergey Levine},
  title        = {Visual Foresight: Model-Based Deep Reinforcement Learning for Vision-Based
                  Robotic Control},
  journal      = {CoRR},
  volume       = {abs/1812.00568},
  year         = {2018}
}

@inproceedings{nair2020hierarchical,
  author       = {Suraj Nair and
                  Chelsea Finn},
  title        = {Hierarchical Foresight: Self-Supervised Learning of Long-Horizon Tasks
                  via Visual Subgoal Generation},
  booktitle    = {International Conference on Learning Representations, {ICLR}},
  year         = {2020}
}

@inproceedings{finn2017deep,
  author       = {Chelsea Finn and
                  Sergey Levine},
  title        = {Deep visual foresight for planning robot motion},
  booktitle    = {{IEEE} International Conference on Robotics and Automation, {ICRA}},
  pages        = {2786--2793},
  year         = {2017}
}

@inproceedings{ebert2017selfsupervised,
  author       = {Frederik Ebert and
                  Chelsea Finn and
                  Alex X. Lee and
                  Sergey Levine},
  title        = {Self-Supervised Visual Planning with Temporal Skip Connections},
  booktitle    = {Conference on Robot Learning},
  series       = {Proceedings of Machine Learning Research},
  volume       = {78},
  pages        = {344--356},
  year         = {2017}
}

@inproceedings{vaswani2017attention,
  author       = {Ashish Vaswani and
                  Noam Shazeer and
                  Niki Parmar and
                  Jakob Uszkoreit and
                  Llion Jones and
                  Aidan N. Gomez and
                  Lukasz Kaiser and
                  Illia Polosukhin},
  title        = {Attention is All you Need},
  booktitle    = {Advances in Neural Information Processing Systems},
  pages        = {5998--6008},
  year         = {2017}
}

@article{jonschkowski2015robotic,
  author       = {Rico Jonschkowski and
                  Oliver Brock},
  title        = {Learning state representations with robotic priors},
  journal      = {Auton. Robots},
  volume       = {39},
  number       = {3},
  pages        = {407--428},
  year         = {2015}
}

@inproceedings{babaeizadeh2018sv2p,
  author       = {Mohammad Babaeizadeh and
                  Chelsea Finn and
                  Dumitru Erhan and
                  Roy H. Campbell and
                  Sergey Levine},
  title        = {Stochastic Variational Video Prediction},
  booktitle    = {International Conference on Learning Representations, {ICLR}},
  year         = {2018}
}

@inproceedings{franceschi2020srvp,
  author       = {Jean{-}Yves Franceschi and
                  Edouard Delasalles and
                  Micka{\"{e}}l Chen and
                  Sylvain Lamprier and
                  Patrick Gallinari},
  title        = {Stochastic Latent Residual Video Prediction},
  booktitle    = {International Conference on Machine Learning, {ICML}},
  series       = {Proceedings of Machine Learning Research},
  volume       = {119},
  pages        = {3233--3246},
  year         = {2020}
}

@InProceedings{srinivas2018upn,
  title = 	 {Universal Planning Networks: Learning Generalizable Representations for Visuomotor Control},
  author =       {Srinivas, Aravind and Jabri, Allan and Abbeel, Pieter and Levine, Sergey and Finn, Chelsea},
  booktitle = 	 {International Conference on Machine Learning, {ICML}},
  pages = 	 {4732--4741},
  year = 	 {2018}
}

@inproceedings{agrawal2016poke,
 author = {Agrawal, Pulkit and Nair, Ashvin V and Abbeel, Pieter and Malik, Jitendra and Levine, Sergey},
 booktitle = {Advances in Neural Information Processing Systems},
 title = {Learning to Poke by Poking: Experiential Learning of Intuitive Physics},
 volume = {29},
 year = {2016}
}

@inproceedings{pathak2017curiosity,
  author       = {Deepak Pathak and
                  Pulkit Agrawal and
                  Alexei A. Efros and
                  Trevor Darrell},
  title        = {Curiosity-driven Exploration by Self-supervised Prediction},
  booktitle    = {International Conference on Machine Learning,
                  {ICML}},
  volume       = {70},
  pages        = {2778--2787},
  year         = {2017}
}

@inproceedings{finn2016spatial,
  author       = {Chelsea Finn and
                  Xin Yu Tan and
                  Yan Duan and
                  Trevor Darrell and
                  Sergey Levine and
                  Pieter Abbeel},
  title        = {Deep spatial autoencoders for visuomotor learning},
  booktitle    = {{IEEE} International Conference on Robotics and Automation, {ICRA}},
  pages        = {512--519},
  year         = {2016}
}

@inproceedings{battaglia2016interaction,
  author       = {Peter W. Battaglia and
                  Razvan Pascanu and
                  Matthew Lai and
                  Danilo Jimenez Rezende and
                  Koray Kavukcuoglu},
  title        = {Interaction Networks for Learning about Objects, Relations and Physics},
  booktitle    = {Advances in Neural Information Processing Systems},
  pages        = {4502--4510},
  year         = {2016}
}

@inproceedings{chua2018pets,
  author       = {Kurtland Chua and
                  Roberto Calandra and
                  Rowan McAllister and
                  Sergey Levine},
  title        = {Deep Reinforcement Learning in a Handful of Trials using Probabilistic
                  Dynamics Models},
  booktitle    = {Advances in Neural Information Processing Systems},
  pages        = {4759--4770},
  year         = {2018}
}

@inproceedings{hansen2022tdmpc,
  author       = {Nicklas Hansen and
                  Hao Su and
                  Xiaolong Wang},
  title        = {Temporal Difference Learning for Model Predictive Control},
  booktitle    = {International Conference on Machine Learning, {ICML}},
  series       = {Proceedings of Machine Learning Research},
  volume       = {162},
  pages        = {8387--8406},
  year         = {2022}
}

@inproceedings{florence2021implicit,
  author       = {Pete Florence and
                  Corey Lynch and
                  Andy Zeng and
                  Oscar A. Ramirez and
                  Ayzaan Wahid and
                  Laura Downs and
                  Adrian Wong and
                  Johnny Lee and
                  Igor Mordatch and
                  Jonathan Tompson},
  title        = {Implicit Behavioral Cloning},
  booktitle    = {Conference on Robot Learning},
  series       = {Proceedings of Machine Learning Research},
  volume       = {164},
  pages        = {158--168},
  year         = {2021}
}

@article{hou2026worldmodel,
  author       = {Bohan Hou and Gen Li and Jindou Jia and Tuo An and
                  Xinying Guo and Sicong Leng and Haoran Geng and Yanjie Ze and
                  Tatsuya Harada and Philip Torr and Oier Mees and Marc Pollefeys and
                  Zhuang Liu and Jiajun Wu and Pieter Abbeel and Jitendra Malik and
                  Yilun Du and Jianfei Yang},
  title        = {World Model for Robot Learning: A Comprehensive Survey},
  journal      = {The International Journal of Robotics Research},
  doi          = {10.1177/02783649261488980},
  year         = {2026}
}

@inproceedings{hou2025fire,
  author       = {Bohan Hou and Haoqiang Lin and Xuemeng Song and Haokun Wen and
                  Meng Liu and Yupeng Hu and Xiangyu Zhao},
  title        = {{FiRE}: Enhancing {MLLMs} with Fine-Grained Context Learning for Complex Image Retrieval},
  booktitle    = {Proceedings of the 48th International {ACM SIGIR} Conference on Research and Development in Information Retrieval},
  pages        = {803--812},
  doi          = {10.1145/3726302.3729979},
  year         = {2025}
}

@inproceedings{hou2026interlv,
  author       = {Bohan Hou and Jiuning Gu and Jiayan Guo and Ronghao Dang and
                  Sicong Leng and Xin Li and Xuemeng Song and Jianfei Yang},
  title        = {{InterLV-Search}: Benchmarking Interleaved Multimodal Agentic Search},
  booktitle    = {Advances in Neural Information Processing Systems},
  year         = {2026},
  eprint       = {2605.07510},
  archivePrefix = {arXiv}
}

@article{zhu2026rynnunify,
  author       = {Minghao Zhu and
                  Bohan Hou and
                  Kun Xiang and
                  Zixuan Wang and
                  Yinzhou Tang and
                  Yifei Yang and
                  Zhikai Wang and
                  Tianyi Zhang and
                  Kehan Li and
                  Haoyu Zhao and
                  Siteng Huang and
                  Leigang Qu and
                  Sicong Leng and
                  Dongchi Huang and
                  Xiao Lin and
                  Ronghao Dang and
                  Mingxiu Chen and
                  Shijian Lu and
                  Yue Wang and
                  Xiaodan Liang and
                  Zhenyu Zeng and
                  Deli Zhao and
                  Chengju Liu and
                  Jianfei Yang and
                  Xin Li},
  title        = {{RynnUnify}: Towards Unified Embodied Brain},
  journal      = {CoRR},
  volume       = {abs/2610.32965},
  url          = {https://arxiv.org/abs/2610.32965},
  year         = {2026}
}

@article{dang2026rynnbrain,
  author       = {Ronghao Dang and
                  Jiayan Guo and
                  Bohan Hou and
                  Sicong Leng and
                  Kehan Li and
                  Xin Li and
                  Jiangpin Liu and
                  Yunxuan Mao and
                  Zhikai Wang and
                  Yuqian Yuan and
                  Minghao Zhu and
                  Xiao Lin and
                  Yang Bai and
                  Qian Jiang and
                  Yaxi Zhao and
                  Minghua Zeng and
                  Junlong Gao and
                  Yuming Jiang and
                  Jun Cen and
                  Siteng Huang and
                  Liuyi Wang and
                  Wenqiao Zhang and
                  Chengju Liu and
                  Jianfei Yang and
                  Shijian Lu and
                  Deli Zhao},
  title        = {{RynnBrain}: Open Embodied Foundation Models},
  journal      = {CoRR},
  volume       = {abs/2602.14979},
  year         = {2026}
}

\pdfbookmark[0]{Appendix}{paper-appendix}
\beginappendix
\setcounter{table}{0}
\setcounter{figure}{0}
\setcounter{equation}{0}
\renewcommand{\thetable}{S\arabic{table}}
\renewcommand{\thefigure}{S\arabic{figure}}
\renewcommand{\theequation}{S\arabic{equation}}
\renewcommand{\theHtable}{supp.\arabic{table}}
\renewcommand{\theHfigure}{supp.\arabic{figure}}
\renewcommand{\theHequation}{supp.\arabic{equation}}
\section{Datasets}
\label{sec:supp-datasets}

\subsection{Dataset sources and evaluation set construction}
\label{sec:supp-data-construction}
We use the offline observation--action trajectories adopted by
LeWM~\cite{maes2026lewm} from OGBench-Cube, Push-T, Reacher, and Two-Room.
An \emph{episode} (or trajectory) is a continuous recorded rollout;
a \emph{clip} (or window) is a shorter observation--action segment
sampled within an episode. Following the data preparation in
LeWM~\cite{maes2026lewm}, we construct training clips without crossing
episode boundaries and resize RGB observations to $224\times224$.
The clips are divided into 90\% training and 10\% validation subsets
at the clip level.

For the goal-conditioned planning evaluation in Sec.~4.2
of the main paper, each evaluation case consists of a
start observation and a goal observation. Following the
start--goal sampling procedure of LeWM~\cite{maes2026lewm}
and the evaluation scale of Delta-JEPA~\cite{zhang2026deltajepa},
we sample 500 start observations per benchmark from
offline trajectories and use the observation 25 environment
steps later in the same trajectory as the corresponding
goal. The simulator is initialized at the start state,
and the world model plans actions conditioned on the goal
observation. 
The planned actions are then executed in the simulator.
Following LeWM~\cite{maes2026lewm}, success is evaluated
based on cube-to-goal distance for OGBench-Cube,
pusher and block positional errors and block orientation
for Push-T, joint-configuration errors for Reacher,
and agent-to-goal distance for Two-Room.



\subsection{Physical supervision construction}
\label{sec:supp-targets}
As introduced in Sec.~3.2.3 of the main paper, Physical State
Grounding (PSG) uses a state target $s_t$, whereas Physical Transition
Grounding (PTG) uses the corresponding transition target $\Delta s_t$.
Table~\ref{tab:supp-physical-targets} specifies the actual target
components and dimensions used for training. All targets are constructed from visual observations, with depth information additionally used for OGBench-Cube. Specifically, for OGBench-Cube, cube masks are obtained from RGB observations, while depth maps are rendered from recorded simulator states. We back-project the masked depth pixels into 3D camera coordinates, compute their coordinate-wise median, and transform the resulting position estimate into world coordinates.

\begin{table}[!htbp]
\centering
\small
\setlength{\tabcolsep}{4pt}
\caption{Physical supervision targets and their dimensions.}
\label{tab:supp-physical-targets}
\begin{tabularx}{\columnwidth}{@{}lX@{}}
\toprule
Benchmark & State and transition targets \\
\midrule
OGBench-Cube &
\textbf{State:} visible-surface cube position in world XYZ (m) (3D).
\newline
\textbf{Transition:} XYZ displacement (3D). \\
\addlinespace[2pt]
Push-T &
\textbf{State:} pusher XY, block-centroid XY, $\sin\theta$, $\cos\theta$,
and block-local relative XY (8D).
\newline
\textbf{Transition:} pusher and block XY displacements,
wrapped rotation change, and relative-XY change (7D). \\
\addlinespace[2pt]
Reacher &
\textbf{State:} fingertip image XY (2D).
\newline
\textbf{Transition:} fingertip XY displacement (2D). \\
\addlinespace[2pt]
Two-Room &
\textbf{State:} agent-centroid image XY (2D).
\newline
\textbf{Transition:} agent XY displacement (2D). \\
\bottomrule
\end{tabularx}
\end{table}

\section{Implementation details}
\label{sec:supp-implementation}

\subsection{Training settings}
\label{sec:supp-training}
We adopt the backbone architecture and general optimization settings from LeWM~\cite{maes2026lewm}. For the training objective in
Eq.~(9) of the main paper, we set
$\lambda_a=\lambda_p=3$ and $\lambda_{\mathrm{SIG}}=0.01$,
with the weight of $\mathcal{L}_{\mathrm{pred}}$ fixed to 1.

\subsection{Baseline setup}
\label{sec:supp-baselines}
For the planning performance comparison in Sec.~4.2 (Table~1
of the main paper), we evaluate LeWM~\cite{maes2026lewm} using
its released checkpoints and reproduce DINO-WM~\cite{zhou2025dinowm}
following the implementation and training settings reported in
LeWM~\cite{maes2026lewm}. As the official Delta-JEPA
implementation~\cite{zhang2026deltajepa} is not publicly available,
we report its planning results from the original publication.
For the world-model analyses in Sec.~4.4, we use the Delta-JEPA
checkpoints and implementation released by
\citet{oberweger2026pointlewm}, together with
the released LeWM checkpoints.

\subsection{Ablation definitions}
\label{sec:supp-direct}
For the Direct variants reported in the RQ1 ablation study
(Sec.~4.3, Table~2 of the main paper), we retain the same
encoder--predictor architecture, matched initialization, and
training settings as Res-JEPA, but predict the future latent
representation directly rather than an explicit residual.
The predicted future latent is then converted into a latent change
for PRAG and PTG as follows:
\begin{equation}
\begin{aligned}
\hat z_{t+T}^{\mathrm{dir}}
    &= F_{\theta}^{\mathrm{dir}}(z_{\leq t},a_{\leq t+T-1}),\\
\widehat{\Delta z}_{t}^{\mathrm{dir}}
    &= \hat z_{t+T}^{\mathrm{dir}}-\operatorname{sg}(z_t).
\end{aligned}
\label{eq:supp-direct}
\end{equation}

\subsection{World-model analysis settings}
\label{sec:supp-diagnostics}

This section provides further details on the evaluation
settings for the three world-model analyses reported
in Sec.~4.4 of the main paper.

\begin{table}[!t]
\centering
\setlength{\tabcolsep}{4pt}
\caption{Planning success rates (\%) of Res-JEPA on
OGBench-Cube across three training seeds. Each
checkpoint is evaluated with three evaluation seeds
on the same 500 start--goal cases. Mean and SD are
computed over the three evaluations.}
\label{tab:supp-multiseed}
\begin{tabular}{@{}lccccc@{}}
\toprule
Seed & Eval. 1 & Eval. 2 & Eval. 3 & Mean & SD \\
\midrule
0 & 94.20 & 95.40 & 96.60 & 95.40 & 1.20 \\
1 & 95.20 & 95.00 & 96.20 & 95.47 & 0.64 \\
2 & 94.40 & 94.80 & 96.60 & 95.27 & 1.17 \\
\bottomrule
\end{tabular}
\end{table}

\noindent\textbf{World-state understanding
(Table~3 of the main paper).}
To assess how well the learned representations
preserve action and physical information, we follow
LeWM~\cite{maes2026lewm} and train ridge-regularized
linear probes using matched observation--action windows. We sample
12,000/2,000/2,000 clips/windows from the training,
validation, and test episode splits, respectively. 
For evaluation, we select 128 windows per benchmark
from the 2,000-window test set. Each selected window
provides a starting observation and its corresponding
observation--action history for latent prediction.

\smallskip
\noindent\textbf{Nearby action discrimination
(Table~4 of the main paper).}
To examine whether predicted latent transitions can distinguish nearby actions that lead to different physical outcomes, we construct pairs of similar action sequences with distinguishable physical effects. Specifically, we randomly sample 128 clips per benchmark that satisfy benchmark-specific interaction criteria, 
using the current observation in each selected clip as the starting point.
For OGBench-Cube, we select clips in which the cube either moves by at least 1~mm over one prediction step or is within 60~mm of the end-effector at the starting observation, indicating actual or potential interactions. For Push-T, where pusher--block interactions are intrinsic to the task, we sample clips across different pusher--block contact configurations.

For each starting observation, we take the subsequent action sequence spanning one model prediction step as the anchor and generate 15 perturbed variants, yielding 16 candidate action sequences in total. We identify nearby pairs based on a normalized RMS action distance of at most 0.10, computed using LeWM's action standard deviations. We then execute all 16 sequences from the same simulator state to obtain their corresponding physical outcomes. Among the nearby pairs, we retain those that produce sufficiently different physical outcomes according to benchmark-specific criteria. For OGBench-Cube, we retain pairs per observation whose resulting cube displacements differ by at least 1~mm, yielding 512 pairs. For Push-T, we retain pairs whose resulting block translations differ by at least 2 pixels or rotations by at least $2^\circ$, yielding 411 pairs. 

We evaluate the same selected pairs for all models using the action and physical-transition probes trained for Table~3. For each pair, we compare the differences in the decoded actions and predicted physical transitions with the corresponding ground-truth differences.



\smallskip
\noindent\textbf{Candidate selection quality
(Table~5 of the main paper).}
To evaluate candidate ranking under goal-conditioned planning, we construct 128 start--goal evaluation cases from OGBench-Cube test episodes. For each randomly selected starting observation, we use the observation one planning
horizon (25 environment steps) later in the same
episode as the goal.
To compare the models on the same candidate actions, we construct a shared candidate bank from their CEM outputs. For each evaluation case, each model generates 300 final CEM candidates, from which we randomly sample 16 action sequences. Combining the samples from all three models yields a shared bank of 48 action sequences. We then evaluate all three models on this shared bank. 
Each candidate is executed from the same starting state for 25 environment steps, with its final cube-center-to-goal-center distance serving as the ground-truth cost. Each model then ranks the shared candidates using its predicted goal costs.  Evaluation metrics are averaged over the eight candidate-generation seeds for each case and then across the 128 cases.%

\section{Additional experiments}
\label{sec:supp-extra}

\begin{table}[!t]
\centering
\setlength{\tabcolsep}{4pt}
\caption{Planning success rates (\%) under vision-derived and
simulator-derived physical supervision, averaged over three
evaluations on 500 matched start--goal cases per benchmark.}
\label{tab:supp-supervision}
\begin{tabular}{@{}lrr@{}}
\toprule
Benchmark & Vision-derived & Simulator-derived \\
\midrule
OGBench-Cube & 95.40 & 94.87 \\
Push-T & 89.40 & 89.40 \\
Reacher & 84.00 & 84.13 \\
Two-Room & 100.00 & 100.00 \\
\bottomrule
\end{tabular}
\end{table}

\providecommand{\planningcasewidth}{\textwidth}
\begin{figure*}[!t]
\centering
\includegraphics[width=\planningcasewidth]{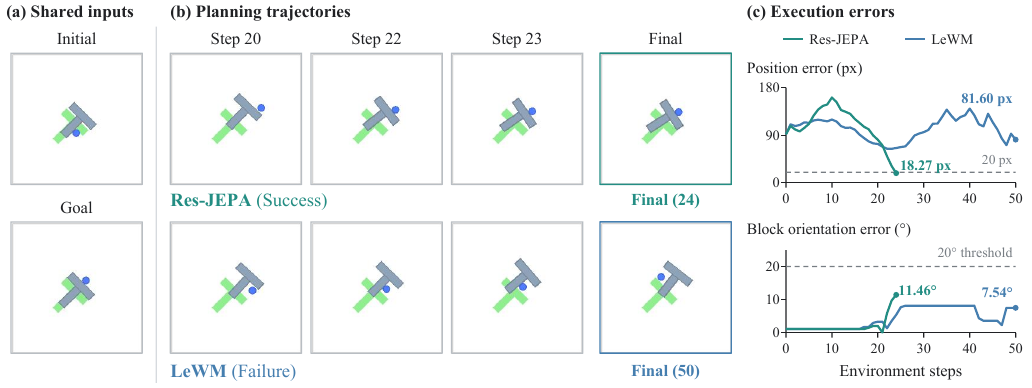}
\caption{Goal-conditioned execution on Push-T. Res-JEPA satisfies
both position and orientation success criteria at step 24, whereas
LeWM does not succeed within the 50-step budget. The right panels
show position and block-orientation errors.}
\label{fig:supp-pusht}
\end{figure*}

\begin{figure*}[!t]
\centering
\includegraphics[width=\planningcasewidth]{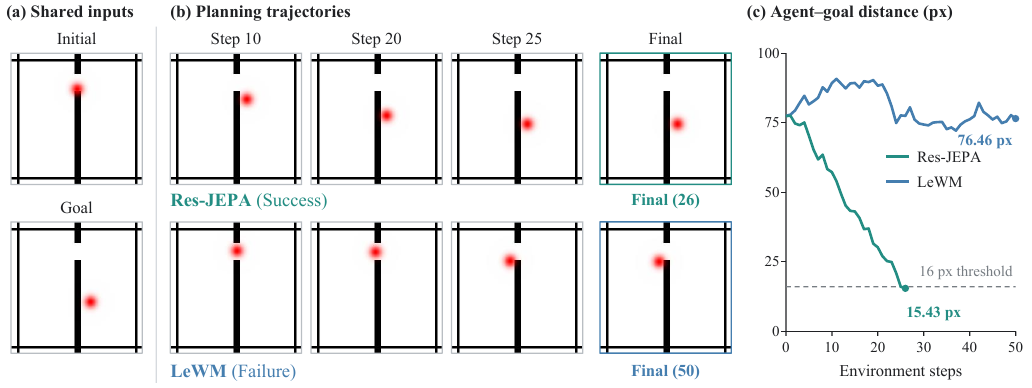}
\caption{Goal-conditioned execution on Two-Room. Res-JEPA reaches
the goal at step 26, whereas LeWM remains outside the success
threshold at step 50. The right panel shows the agent--goal distance.}
\label{fig:supp-tworoom}
\end{figure*}

\subsection{Multi-seed evaluation on OGBench-Cube}
\label{sec:supp-multiseed}

OGBench-Cube exhibits the largest performance improvement
in the main planning comparison (Sec.~4.2, Table~1).
We therefore evaluate Res-JEPA on this benchmark using
three training seeds (0, 1, and 2). For each trained
checkpoint, we perform three planning
evaluations with different evaluation seeds on the same
500 start--goal cases.

Table~\ref{tab:supp-multiseed} reports the individual
success rates and their mean and sample standard
deviation for each training seed. The consistently high success rates across training seeds
demonstrate the stability of Res-JEPA's strong performance.

\subsection{Vision-derived vs. simulator-derived physical supervision}
\label{sec:supp-supervision-sources}
To evaluate the effectiveness of our vision-driven physical supervision (introduced in Sec.~3.2.3 of the main paper), we compare Res-JEPA trained with vision-derived physical targets against the same model trained with physical targets obtained directly from the simulator, following the conventional simulator-based supervision paradigm.
To ensure a fair comparison, we keep the training samples,
model architecture, loss weights, and evaluation settings
unchanged, with normalization statistics computed separately for
each supervision source. 

Table~\ref{tab:supp-supervision}
reports the resulting planning success rates. The results show that vision-derived physical supervision achieves planning performance comparable to conventional simulator-derived supervision across all four benchmarks. This demonstrates that physical cues derived from visual observations can effectively supervise the learning of action-related latent dynamics, offering a viable alternative to conventional simulator-based physical supervision without requiring ground-truth physical measurements.

\begin{figure}
\centering
\includegraphics[width=\columnwidth]{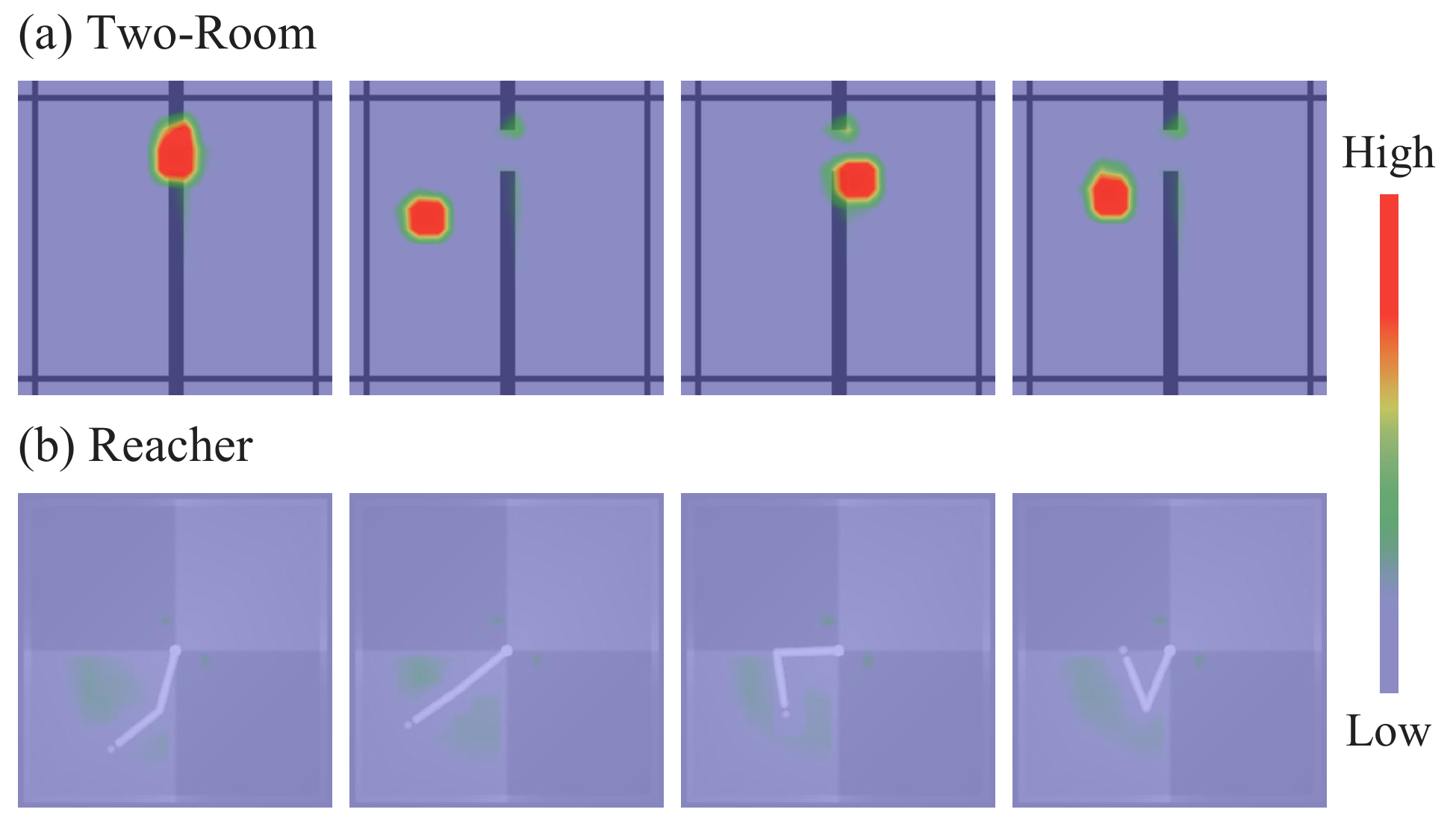}
\caption{Additional encoder attention visualizations of Res-JEPA on
(a) Two-Room and (b) Reacher. Class-token-to-patch attention is
averaged across heads and Transformer layers 4--7 and mapped onto
the RGB observations.}

\label{fig:supp-attention}
\end{figure}

\subsection{Additional goal-conditioned planning cases}
\label{sec:supp-rollouts}

To complement the OGBench-Cube planning example in
Sec.~4.4 (Fig.~3) of the main paper, we provide
additional goal-conditioned planning comparisons
on Push-T and Two-Room.

In Push-T (Fig.~\ref{fig:supp-pusht}), Res-JEPA
successfully controls the pusher--block interaction
to reach the target pose, whereas LeWM fails to
reduce the position error below the success
threshold. In Two-Room (Fig.~\ref{fig:supp-tworoom}),
Res-JEPA navigates through the doorway and reaches
the goal, while LeWM remains near the dividing wall.

These cases illustrate more effective planning
in tasks involving object interactions and
spatial constraints.

\subsection{Additional encoder attention visualizations}
\label{sec:supp-attention}

We extend the encoder-attention visualization in
Sec.~4.4 (Fig.~4) of the main paper to Two-Room
and Reacher, using the same extraction procedure.
As shown in Fig.~\ref{fig:supp-attention}, the encoder
assigns higher attention weights to task-relevant
regions, suggesting that the learned representations
emphasize task-relevant visual information.

\end{document}